# DEPTH-GUIDED COLONOSCOPY REGION SEGMENTATION VIA DIFFUSION-BASED TEMPORAL MODELING

Daining Ma[1,†] Sijia Du[1,†] Qingwei Zhang[3] Yaqi Wang[2] Dahong Qian[1,*]

[1] School of Biomedical Engineering, Shanghai Jiao Tong University, Shanghai, China

[2] Innovation Center for Electronic Design Automation Technology, Hangzhou Dianzi University, Hangzhou, China

[3] Division of Gastroenterology and Hepatology, Shanghai Institute of Digestive Disease, NHC Key Laboratory of Digestive Diseases, Renji Hospital, Shanghai Jiao Tong University School of Medicine, Shanghai, China

## ABSTRACT

Accurate colonic region localization supports lesion reporting and colonoscopy quality assessment by assigning anatomical labels to video intervals. However, similar mucosal appearances across regions and redundant observations challenge 2D appearance-based temporal segmentation. Beyond visual appearance, anatomical geometry from predicted depth offers complementary cues for distinguishing colonic regions. To exploit these cues, we propose a depth-guided framework built on diffusion-based temporal modeling, incorporating depth into keyframe selection and feature representation. First, depth-guided keyframe selection (DGKS) combines appearance and depth cues to identify informative views. Second, depth-conditioned residual adaptation (DCRA) introduces depth-derived spatial residuals into RGB features, enabling the diffusion model to jointly use geometric and appearance cues for temporal segmentation. On CAS-Colon, the framework outperforms representative temporal segmentation methods, achieving an Edit score of 89.24%. It also achieves the best performance among evaluated methods on external REAL-Colon. These results demonstrate the potential of depth-derived geometry for colonic region segmentation.

## 1. INTRODUCTION

Colorectal cancer (CRC) is the third most common malignancy and the second leading cause of cancer-related death worldwide [1]. As the gold standard for CRC screening, colonoscopy enables the detection and removal of precancerous polyps to reduce cancer risk [2]. Colonic region segmentation assigns anatomical labels to video intervals, supporting lesion-location reporting, follow-up, and quality assessment in CRC screening [3]. However, as shown in Fig. 1, similar mucosal appearances, viewpoint changes, blur, reflections, and redundant observations make colonic region segmentation challenging.

Previous methods used magnetic imaging (Shah et al. [4]), camera trajectory estimation (Yao et al. [5]), or anatomical landmark detection (Che et al. [6]). However, these approaches require additional sensors, suffer from accumulated motion errors, or depend on reliable landmark visibility, respectively. Saito et al. [7] used a convolutional neural network (CNN) to classify individual colonoscopy images, but single-frame predictions lack the temporal context needed to distinguish visually similar regions.

Temporal segmentation models, including MS-TCN++ [8], ASFormer [9], ColonTCN [10], and OColT [11], use cross-frame context to improve prediction consistency, demonstrating the value of temporal modeling. Beyond temporal context, fold morphology and lumen shape provide anatomical cues for colonic region recognition [12]. Previous work has exploited fold-edge features [13], but 2D contours do not explicitly describe their three-dimensional structure. Predicted depth offers an explicit estimate of geometric variations, providing complementary cues for identifying informative views and characterizing anatomical structures, both of which are important for accurate colonoscopy region segmentation. In this paper, we therefore explore its use to enhance anatomical feature representation for colonic region segmentation.

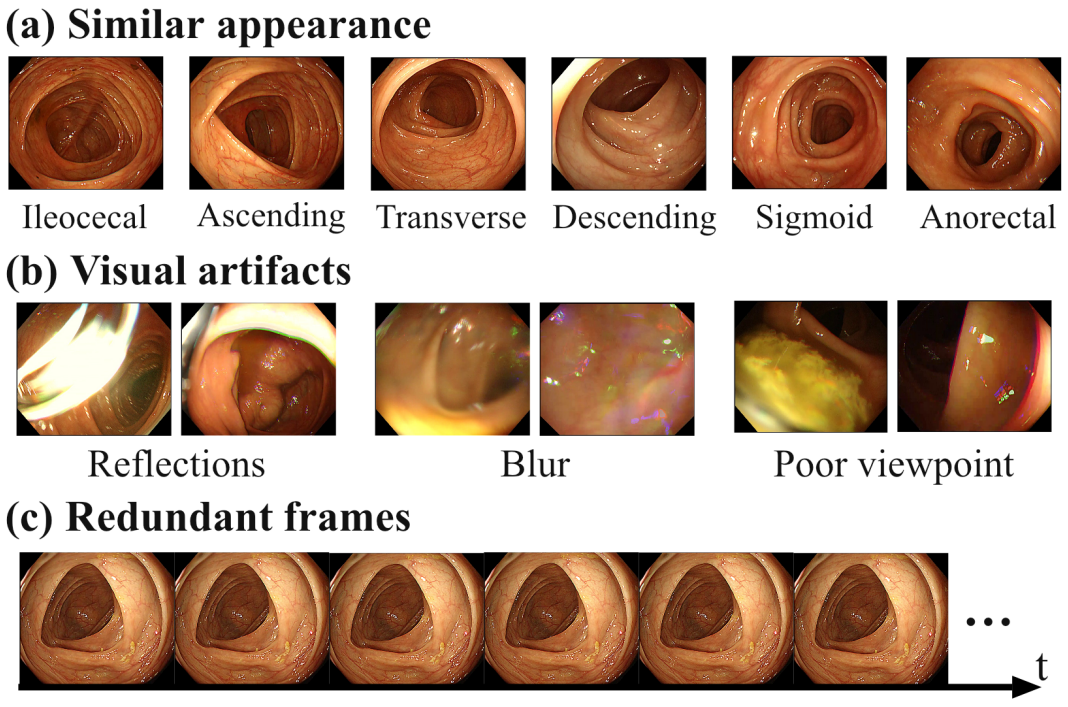

Fig. 1. Data challenges in colonoscopy region segmentation.

Specifically, we propose a depth-guided temporal segmentation framework that uses depth to select informative frames and adapt spatial features for temporal prediction. The framework is based on DiffAct [14]. It first selects keyframes using appearance and depth cues, then adds depth-derived features to produce adapted features that guide diffusion-based prediction of colonic region labels. Our contributions are as follows:

• To select informative frames for colonic region recognition, we propose depth-guided keyframe selection (DGKS), which combines depth gradients with appearance changes and keypoint counts, incorporating geometric cues into frame selection under a fixed input budget.

• To strengthen the representation of anatomical structure, we propose depth-conditioned residual adaptation (DCRA), which adjusts RGB features using depth-derived spatial residuals. These adjustments allow spatial geometric cues to complement appearance in sequence prediction.

• Experiments on CAS-Colon and direct external testing on REAL-Colon show higher mean accuracy and segmental F1 than other methods. Results further demonstrate the value of explicitly incorporating depth information into colonic region segmentation.

† Equal contribution.

* Corresponding author: Email: dahong.qian@sjtu.edu.cn

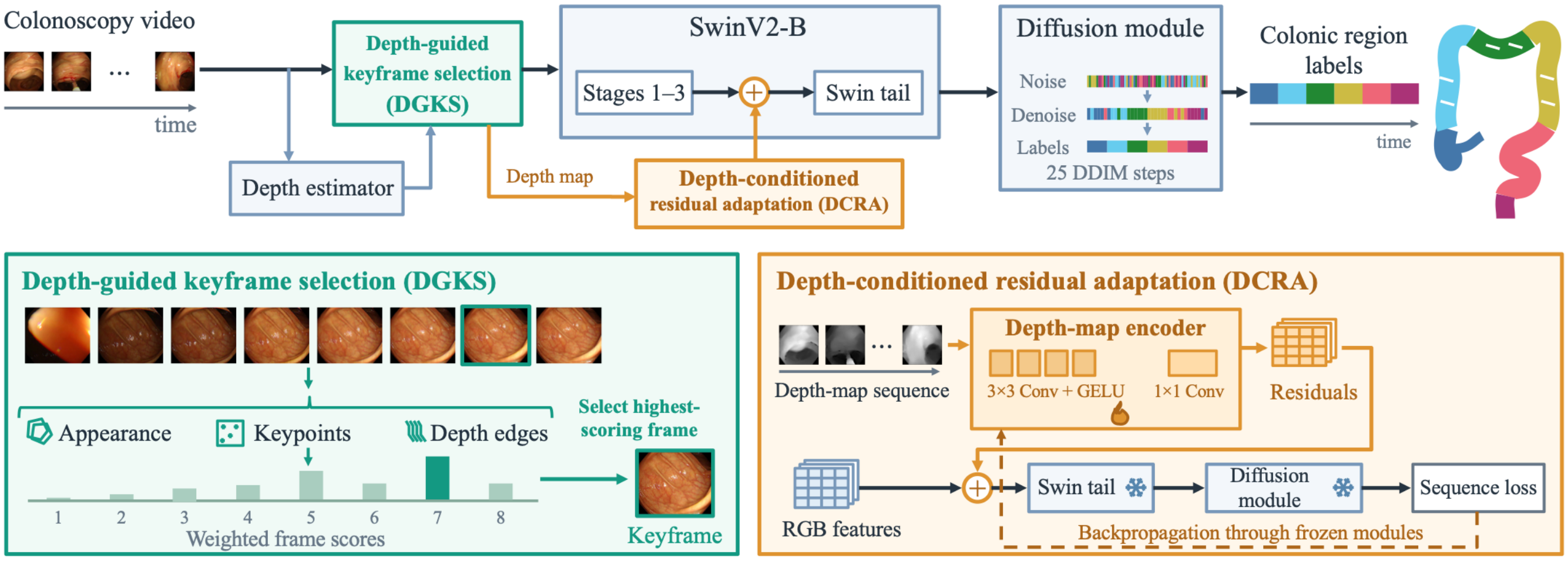

Fig. 2. Overview of the depth-guided diffusion framework. DGKS selects keyframes from the video. DCRA adapts SwinV2-B RGB features using residuals encoded from aligned depth maps. The adapted feature sequence conditions iterative diffusion denoising to produce a colonic region label sequence.

# 2. METHODS

As shown in Fig. 2, we propose a diffusion-based framework that incorporates depth guidance into frame selection and feature adaptation for the temporal segmentation of colonoscopy videos into anatomical regions. Specifically, DGKS selects informative frames using appearance and depth cues to reduce redundancy. DCRA then adapts their RGB features with residuals encoded from aligned depth maps. The adapted feature sequence conditions the diffusion module to predict frame-wise colonic region labels.

## 2.1. Preliminaries: diffusion action segmentation

To model temporal dependencies between colonic regions, we adopt DiffAct [14] as our temporal predictor. Unlike previous multi-stage methods that progressively refine an initial prediction, DiffAct formulates temporal segmentation as conditional label-sequence generation through iterative denoising. Given an ordered sequence of colonoscopy frames $X = \{I_i\}_{i=1}^{T}$, where $I_i \in \mathbb{R}^{H \times W \times 3}$, a visual feature extractor produces temporally aligned features $F \in \mathbb{R}^{T \times D}$. A temporal encoder computes $E = h_{\phi}(F)$, which serves as the video condition for the denoising decoder.

During training, Gaussian noise is added to the one-hot region-label sequence $Y_0 \in \{0,1\}^{T \times C}$ at a randomly sampled diffusion step $s$:

$$Y_s = \sqrt{\overline{\alpha}_s} Y_0 + \sqrt{1 - \overline{\alpha}_s} \epsilon. \tag{1}$$

Here, $C$ is the number of region classes, $\epsilon \sim \mathcal{N}(0, \mathbf{I})$, and $\overline{\alpha}_s$ is the cumulative noise-schedule coefficient.

At inference, the decoder predicts clean class probabilities conditioned on the encoded video features $E$:

$$P_s = g_{\psi}(\hat{Y}_s, s, E). \tag{2}$$

These probabilities guide the DDIM update:

$$\hat{Y}_{s-1} = \sqrt{\overline{\alpha}_{s-1}} P_s + \sqrt{1 - \overline{\alpha}_{s-1} - \sigma_s^2} \, \frac{\hat{Y}_s - \sqrt{\overline{\alpha}_s} P_s}{\sqrt{1 - \overline{\alpha}_s}} + \sigma_s \epsilon. \tag{3}$$

Here, $\sigma_s$ controls the sampling noise. DDIM sampling iterates over selected steps, with $s-1$ denoting the preceding selected step.

## 2.2. Depth-guided keyframe selection (DGKS)

Colonoscopy videos contain many similar mucosal views, resulting in redundant observations for temporal segmentation. DGKS selects informative keyframes under a fixed frame budget. We first train a ResNet-50 classifier [15] to identify and remove blurred frames. However, it does not address redundancy among clear frames. Inspired by Sasmal et al. [16], we therefore score the remaining candidates using appearance change $\mathrm{a_n}$, ORB keypoint count $\mathrm{p_n}$, and depth-gradient strength $\mathrm{g_n}$. These measure changes in image appearance, the number of local visual features, and spatial variation in predicted depth, respectively.

For candidate $\mathrm{n}$, appearance change $\mathrm{a_n}$ is first computed from the seven grayscale Hu moments $\mathrm{\mu_{n,j}}$:

$$\begin{gathered} \mathrm{h_{n,j}} = -\mathrm{sgn}\left(\mathrm{\mu_{n,j}}\right) \log_{10}\left(\left|\mathrm{\mu_{n,j}}\right| + 10^{-10}\right), \\ \mathrm{a_n} = \|\mathrm{h_n} - \mathrm{h_{n-1}}\|^2, \mathrm{j} = 1, \ldots, 7 \end{gathered} \tag{4}$$

Here, $\mathrm{h_n}$ stacks the seven transformed moments, and $\mathrm{n} - 1$ denotes the preceding clear candidate.

The keypoint score $\mathrm{p_n}$ is the number of ORB keypoints detected in the current frame. Furthermore, to capture variations in mucosal structure that may not be evident from RGB appearance alone, we also measure spatial variation in the relative depth map predicted by Du et al. [17]. After smoothing the depth map with a $5 \times 5$ Gaussian filter, DGKS computes horizontal and vertical responses $\mathrm{G_{x,n}}$ and $\mathrm{G_{y,n}}$ using $3 \times 3$ Sobel filters. Their mean magnitude defines the depth score:

$$\mathrm{g_n} = \frac{1}{|\Omega|} \sum_{\mathrm{u} \in \Omega} \sqrt{\mathrm{G_{x,n}(u)^2} + \mathrm{G_{y,n}(u)^2}}. \tag{5}$$

Here, $\Omega$ is the depth-map pixel domain. This depth score adds a measure of predicted surface variation to the two appearance-based scores, favoring views with stronger depth variation across the lumen and folds.

Each score is independently min–max normalized within the video, forming the cue vector $\mathrm{v_n} = (\mathrm{\tilde{a}_n}, \mathrm{\tilde{g}_n}, \mathrm{\tilde{p}_n})^{\top}$. During prolonged observation, some cues may remain nearly constant. We adapt their relative importance to local temporal variation by using absolute changes between consecutive candidates to determine cue weights:

$$\begin{gathered} \mathrm{\delta_{n,k}} = \left|\mathrm{v_{n,k}} - \mathrm{v_{n-1,k}}\right|, \qquad \mathrm{w_{n,k}} = \frac{\mathrm{\delta_{n,k}}}{\sum_{\mathrm{q}=1}^{3} \mathrm{\delta_{n,q}} + 10^{-8}}, \\ \mathrm{F_n} = \sum_{\mathrm{k}=1}^{3} \mathrm{w_{n,k}} \, \mathrm{v_{n,k}}. \end{gathered} \tag{6}$$

This weighting increases the contribution of locally varying cues and decreases that of stable cues. The final score combines these weights with the normalized cue values to rank candidates within each eight-frame block.

Finally, we retain the highest-scoring frame from each non-overlapping block of eight candidates and pass its RGB image, aligned depth map, and original timestamp to the subsequent feature adaptation module.

### 2.3. Depth-conditioned residual adaptation (DCRA)

DCRA complements RGB color and texture with geometric cues from predicted depth. It encodes relative depth variations as spatial residuals that adjust RGB features before temporal prediction, allowing the model to use appearance and local geometry jointly.

**Depth encoding**. We first translate depth structure into spatial adjustments to RGB features. For each selected frame $t$, let $D_t$ denote the aligned predicted depth map after frame-wise min–max normalization. A lightweight encoder $C_\theta$, comprising four $3 \times 3$ convolution–GELU blocks and a $1 \times 1$ projection, produces a residual matching the dimensions of $H_t$:

$$A_t = C_\theta(D_t) \in \mathbb{R}^{16 \times 16 \times 512} \tag{7}$$

**Residual feature adaptation.** Let $H_t \in \mathbb{R}^{16 \times 16 \times 512}$ denote the RGB feature map extracted from the third stage of SwinV2-B [18]. We add $A_t$ to $H_t$ so that geometric cues modify spatial features before global pooling. The frozen Swin tail $F$, comprising patch merging, stage 4, normalization, and average pooling, converts the adjusted feature map into the adapted frame vector:

$$z_t = F(H_t + A_t) \in \mathbb{R}^{1024}. \tag{8}$$

During training, the final projection of $C_\theta$ is zero-initialized, giving $A_t = 0$ and $z_t = F(H_t)$ initially. Swin and diffusion parameters trained from RGB features remain frozen; sequence-level gradients pass through both to train only $C_\theta$.

## 3. EXPERIMENTS AND RESULTS

### 3.1. Datasets

We conduct experiments on two datasets. CAS-Colon [12] is used for five-fold cross-validation, with labels unified into six regions: ileocecal, ascending, transverse, descending, sigmoid, and anorectal. We use 77 videos after excluding video 75 because of timestamp discontinuities. For external testing, we use 60 REAL-Colon videos [19]. Each CAS-trained model is evaluated on the entire external dataset without fine-tuning. Frames labeled outside, insertion, or uncertain are excluded.

### 3.2. Evaluation metrics

Following DiffAct [14], we report frame accuracy (Acc), normalized segment-sequence edit similarity (Edit), and segmental F1 at intersection-over-union (IoU) thresholds of 10%, 25%, and 50% (F1@10/25/50). Acc evaluates frame classification, while Edit and F1 assess sequence structure. Higher values indicate better performance for all metrics. We report the mean and sample standard deviation across five folds.

### 3.3. Implementation details

Experiments are conducted on NVIDIA RTX 4090 GPUs using PyTorch 1.10.0 and CUDA 11.3. We adopt a two-stage training strategy. First, SwinV2-B is fine-tuned for colonic region classification, and the diffusion module is trained using the extracted RGB features. Second, DCRA introduces depth information, and only its CNN depth encoder is trained, while SwinV2-B and the diffusion module remain frozen. The diffusion module and DCRA encoder are trained using Adam with a weight decay of $1 \times 10^{-4}$ and initial learning rates of $5 \times 10^{-4}$ and $5 \times 10^{-5}$, respectively. Each is trained for 1,000 epochs, with 100 epochs of linear warm-up followed by cosine learning-rate decay. Inference uses 25 DDIM sampling steps with $\eta = 1$, followed by temporal median filtering with a window size of 30.

Table 1. CAS-Colon results (mean ± sample standard deviation across five folds). Best means are bold. OCD denotes ordinal-constrained decoding.

| Model | Acc. | Edit | F1@10 | F1@25 | F1@50 |
| --- | --- | --- | --- | --- | --- |
| MS-TCN++ | 68.80 ±6.50 | 76.10 ±6.38 | 74.68 ±9.58 | 70.11 ±10.14 | 53.54 ±9.26 |
| ColonTCN | 67.65 ±4.75 | 44.27 ±6.24 | 44.05 ±9.91 | 40.40 ±9.20 | 30.96 ±7.43 |
| OColT (OCD) | 67.89 ±6.50 | 82.03 ±4.27 | 80.62 ±9.43 | 75.96 ±9.13 | 58.53 ±8.26 |
| ASFormer | 69.32 ±7.23 | 83.93 ±4.10 | 83.63 ±7.39 | 78.27 ±8.74 | 62.98 ±7.33 |
| **Ours** | **69.89 ±7.85** | **89.24 ±5.86** | **88.76 ±5.68** | **85.00 ±6.88** | **67.51 ±7.93** |

Table 2. REAL-Colon external testing of CAS-trained models.

| Model | Acc. | Edit | F1@10 | F1@25 | F1@50 |
| --- | --- | --- | --- | --- | --- |
| MS-TCN++ | 35.80 ±3.60 | 35.16 ±3.07 | 26.46 ±3.36 | 19.97 ±2.48 | 10.66 ±2.19 |
| ColonTCN | 33.43 ±2.51 | 9.79 ±1.14 | 6.93 ±0.75 | 4.46 ±0.73 | 2.04 ±0.39 |
| OColT (OCD) | 33.07 ±2.04 | 35.75 ±3.67 | 25.94 ±2.04 | 18.70 ±1.66 | 9.89 ±1.35 |
| ASFormer | 39.61 ±1.99 | 45.88 ±2.20 | 36.46 ±2.14 | 27.60 ±1.95 | 15.15 ±1.11 |
| **Ours** | **45.18 ±1.25** | **55.99 ±1.42** | **47.85 ±1.52** | **35.98 ±1.45** | **18.94 ±1.09** |

Table 3. CAS-Colon component ablations. Without DGKS, the first frame in each eight-frame block is selected; without DCRA, RGB baseline features are used.

| DGKS | DCRA | Acc. | Edit | F1@10 | F1@25 | F1@50 |
| --- | --- | --- | --- | --- | --- | --- |
| — | — | 68.22 ±6.93 | 88.09 ±4.82 | 87.94 ±5.85 | 81.39 ±7.05 | 64.61 ±8.24 |
| — | ✓ | 68.76 ±6.30 | 88.31 ±4.54 | 87.82 ±6.26 | 81.85 ±6.94 | 65.53 ±7.29 |
| ✓ | — | 69.74 ±8.46 | 88.04 ±6.03 | 86.34 ±7.41 | 81.15 ±9.10 | 64.34 ±9.78 |
| ✓ | ✓ | **69.89 ±7.85** | **89.24 ±5.86** | **88.76 ±5.68** | **85.00 ±6.88** | **67.51 ±7.93** |

### 3.4. Comparison with representative models

We compare our framework with colonoscopy-specific methods ColonTCN [10] and OColT with ordinal-constrained decoding (OCD) [11], and general-purpose TAS models MS-TCN++ [8] and ASFormer [9]. As shown in Table 1, our method achieves the highest mean scores across all five metrics. Compared with ASFormer, the second-best method, it improves F1@50 and Edit by 4.53 and 5.31 percentage points, supporting more consistent region-label sequences.

As shown in Table 2, our method achieves the highest mean scores across all five metrics on the external REAL-Colon dataset without fine-tuning. These results provide further evidence of its effectiveness for colonic region segmentation, showing promising performance despite the persistent challenges of cross-dataset generalization.

## 3.5. Ablation study

Table 3 evaluates the individual and combined contributions of DGKS and DCRA. DGKS alone improves Acc by 1.52 percentage points but does not improve segment-level scores, suggesting that depth-guided frame selection primarily benefits frame-level recognition. By further incorporating depth information into RGB features through residual adaptation, DCRA improves F1@50 both with and without DGKS, with a larger gain when DGKS is enabled. Their combination achieves the highest mean scores across all five metrics, supporting the complementary roles of depth-guided frame selection and feature adaptation in improving temporal segmentation.

## 3.6. Visual analysis and interpretation

To examine depth-guided frame selection, feature adaptation, and temporal prediction,we present qualitative results in Figs. 3–5.

We first visualizethe frames selected by DGKS and their scores (Fig. 3). Compared with uniform sampling under the same frame budget, DGKS selects clearer views of the lumen and mucosal folds, as well as complementary wall and lumen observations.

As shown in Fig. 4, “Before injection” visualizes the RMS magnitude of SwinV2-B features $H_t$ across 512 channels on a $16 \times 16$ grid. “Feature injection” overlays the relative residual magnitude $\|A_t\|_2/\|H_t\|_2$ at each spatial location, where $A_t$ is computed in (7) and added to $H_t$ in (8). Warmer colors indicate stronger relative adjustments, concentrated around mucosal folds and lumen contours. The associated timelines show that DCRA corrects transverse-colon misclassifications within a descending-colon interval in Video 36 and reduces the boundary error from 20.8 to 3.6 s in Video 27.

Figure 5 shows that ASFormer's spurious intervals coincide with unstable SwinV2-B predictions, suggesting sensitivity to ambiguous RGB representations. Our framework addresses this ambiguity at both the feature and sequence levels. DCRA adapts SwinV2-B features using depth-derived structural residuals, helping compensate for unreliable appearance cues before temporal modeling. The diffusion module then uses these adapted features to iteratively denoise the label sequence. Despite the limited number of long training videos, this combination produces fewer spurious colonic intervals in these approximately 12-min videos.

# 4. CONCLUSION

This study investigated the potential of depth-derived geometric information for colonic region segmentation within a diffusion-based temporal framework. DGKS selects informative frames using appearance and depth cues, while DCRA enhances RGB features through depth-conditioned residual adaptation. The proposed framework outperformed representative methods on CAS-Colon and maintained superior performance on external REAL-Colon. These results demonstrate the complementary value of depth information for colonic region segmentation.

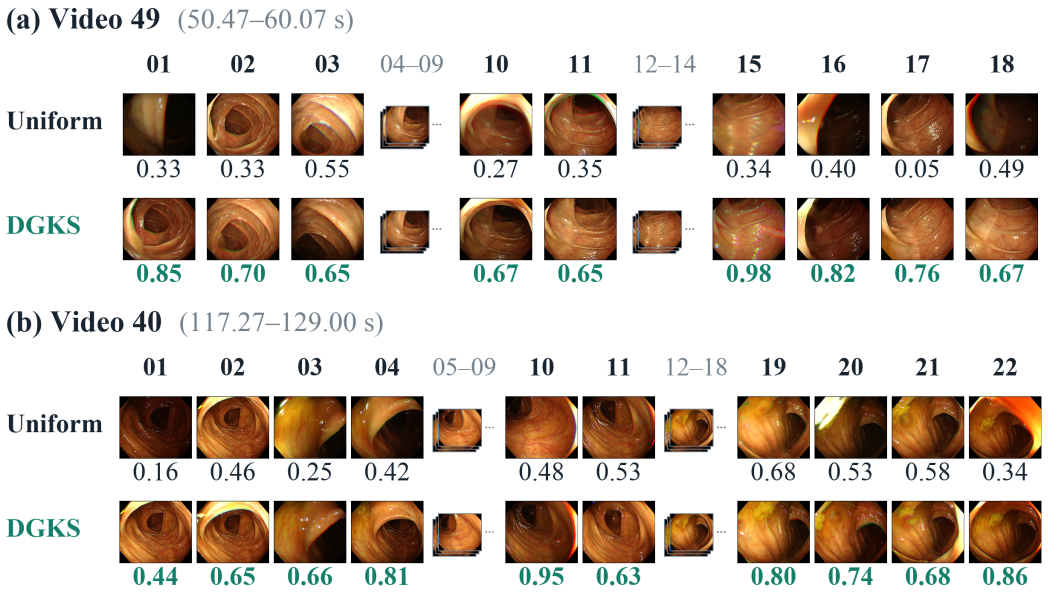

Fig. 3. Uniform and DGKS selections in Videos 49 and 40. Values are selection scores. Stacks denote groups of visually similar frames.

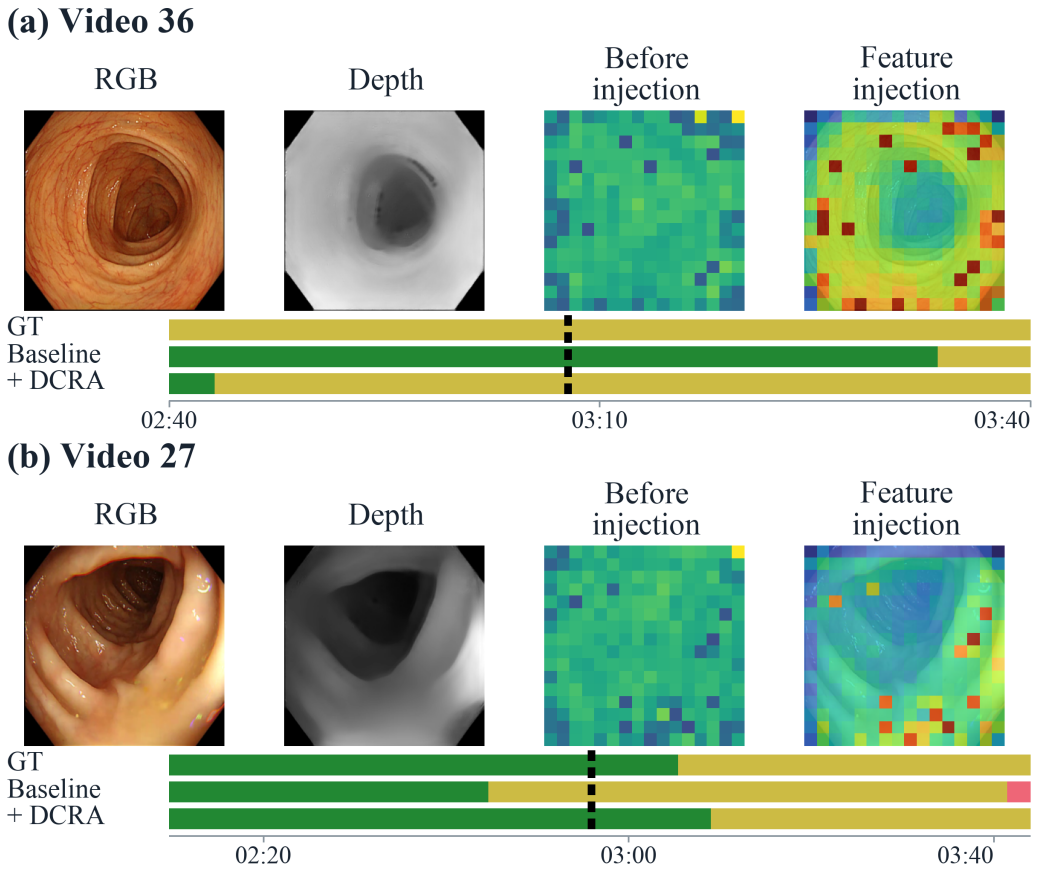

Fig. 4. DCRA features and predictions. Before injection shows RMS magnitudes of $H_t$ across channels. Feature injection shows relative residual magnitudes $\|A_t\|_2/\|H_t\|_2$ . Dashed lines locate the displayed frames.

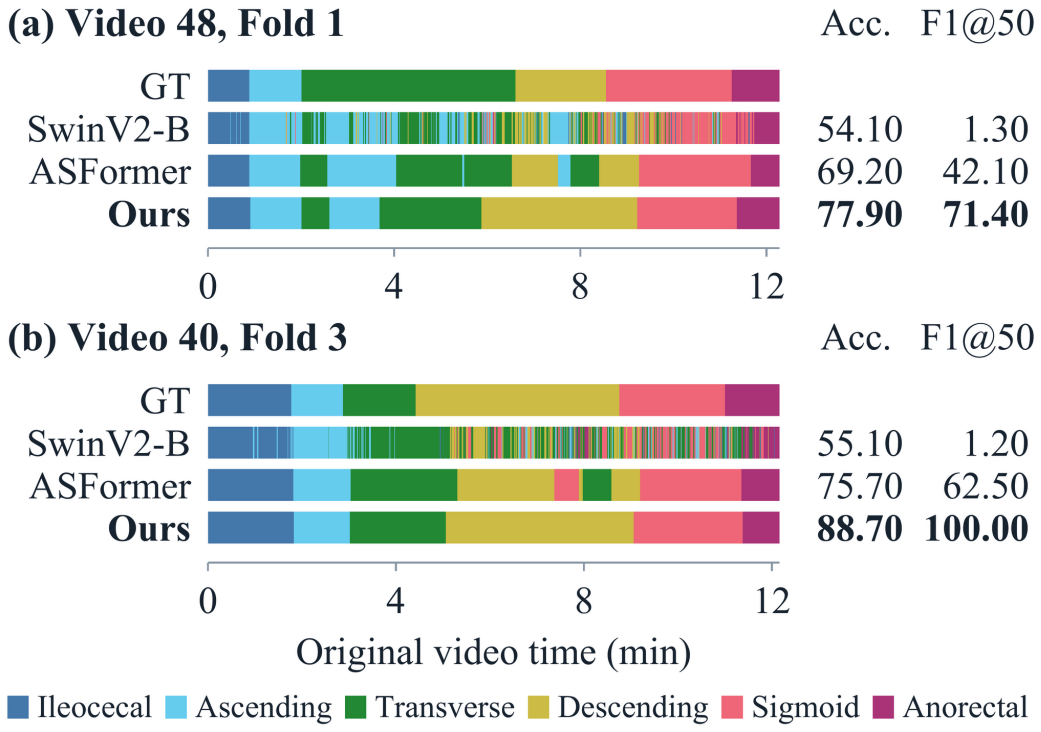

Fig. 5. Full-video prediction comparisons from ground truth, SwinV2-B, ASFormer, and the complete framework (Ours).

## 5. ACKNOWLEDGMENTS

This work was partially supported by Shanghai AIMIC Medical Electronics Co.

OpenAI Codex was used to improve the language of Sections 1–4. After using this tool, the authors reviewed and edited the content as needed and take full responsibility for the content of the publication.